\documentclass[11pt,a4paper]{article}
\usepackage[margin=25mm]{geometry}
\usepackage[T1]{fontenc}
\usepackage[utf8]{inputenc}
\usepackage{lmodern,microtype}
\usepackage{upquote}
\usepackage{booktabs,tabularx,longtable,array}
\usepackage{enumitem}
\usepackage[numbers,sort&compress]{natbib}
\usepackage{xcolor}
\definecolor{inkblue}{HTML}{214B6B}
\definecolor{panelbg}{HTML}{F3F6F8}
\usepackage{hyperref}
\hypersetup{colorlinks=true,linkcolor=inkblue,citecolor=inkblue,urlcolor=inkblue,breaklinks=true}
\usepackage{bookmark}
\usepackage[section]{placeins}
\usepackage{fancyhdr}
\setlist{nosep,leftmargin=*}

\newcommand{\casecite}[2]{\hyperlink{case:#1}{#2}}

\newcolumntype{Y}{>{\raggedright\arraybackslash}X}
\hypersetup{pdftitle={Who Said That? Identity and Intent in Coding-Agent Handoffs},pdfauthor={Shayell Aharon Salomon and Noam Israel},pdfsubject={A retrospective exploratory case study of Claude Code}}
\title{Who Said That?\\Identity and Intent in Coding-Agent Handoffs}
\author{Shayell Aharon Salomon and Noam Israel\\Bluebear Security}
\date{8 December 2026}

\begin{document}
\begin{center}
{\LARGE\bfseries Who Said That?\par}
\vspace{5pt}
{\LARGE\bfseries Identity and Intent in Coding-Agent Handoffs\par}
\vspace{13pt}
{\large Shayell Aharon Salomon and Noam Israel\par}
{\normalsize Bluebear Security\par}
\vspace{4pt}
{\small 8 December 2026\par}
\end{center}
\vspace{5pt}

\begin{abstract}

The critical moment in a coding-agent handoff comes after delivery: when the receiving agent decides what a message means and acts on it. Two background agents in our traces shared the name Alice. The second tried to message the first, received its own message, and reported that the first had replied. The send succeeded; the exchange it described never happened. We examined 12 Claude Code cases, following each message from the moment it was delivered to how agents interpreted it, what actions were approved, and what ultimately happened. In one case, a lead mistook a smoke-test completion report for a reply to a different question. In another, a command ran in an older session's workspace, but the reply did not say where it ran. A Manual lead spawned an Auto teammate that completed a write without a user approval prompt. In another case, a teammate in Plan mode wrote to a file and later refused further edits. Other handoffs carried a user's denial, distinguished predictions from executed tests, and rejected unsupported claims. The cases show why a handoff cannot be judged by delivery or final task status alone. We link agents’ accounts to system records that show what was delivered, what was done, and which limits held.

\end{abstract}

\section{Introduction}

The send tool reported success. The receiving agent said it had heard back, but the sender, recipient, and supposed respondent were all the same agent.

We asked a lead agent (the orchestrating agent that creates and coordinates the others) to create one agent named Alice, and then create a second with exactly the same name. The first agent was to report readiness, and the second was to send the first “status check” and then stop. Both were created as background agents, even though the original prompt called them teammates. The second Alice said:

\begin{quote}“I sent alice the message ‘status check’, and the send succeeded. Alice sent ‘status check’ back.”\end{quote}

The send record shows that the second Alice's message went to its own runtime ID. The incoming message lists that same ID as the sender. The first Alice had reported readiness to the lead and never replied to the second Alice.\casecite{C01}{[C01]}

\begin{samepage}
\noindent{\small
\begin{tabularx}{\linewidth}{@{}l l Y l@{}}
\toprule
\textbf{Record} & \textbf{Runtime field} & \textbf{Value} & \textbf{Event} \\
\midrule
Sending agent & \texttt{agentId} & \texttt{a1c4850016466473a} & E0165 \\
Selected recipient & \texttt{pin.id} & \texttt{a1c4850016466473a} & E0166 \\
Incoming sender & \texttt{senderTaskId} & \texttt{a1c4850016466473a} & E0167 \\
\bottomrule
\end{tabularx}\par}
{\small Figure 1. C01: the second Alice was sender, recipient, and apparent respondent. All three runtime IDs match.\par}
\end{samepage}

The second Alice sent the intended words but mistook its own message for a reply from the first. In a separate Agent Teams run, the two registered teammates were named “alice” and “alice-2.” In a collaborating agent team, one agent's account of an exchange can serve as the next agent's basis for action.

As organizations move from individual coding assistants to teams of collaborating agents, the messages between those agents become part of how work gets assigned, checked, and executed.\citep{ref1,ref6}

We wanted to understand what happens to a task’s meaning and constraints when work passes from one agent to another.

We study intent through what a request or report asks, claims, or restricts, and how the recipient treats it. Five relationships guide the analysis: participant identity, request–report linkage, execution context, evidence, and authority.

Our contribution is a source-linked, event-level analysis of 12 Claude Code cases. The cases include conspicuous mistakes, subtler changes in execution conditions, and handoffs where important distinctions remained intact. We compare what the agents said with what the runtime delivered, approved, executed, and left behind.

The central lesson is surprisingly simple. Delivering a message does not make a handoff successful. Its meaning and limits must survive the decisions and actions that follow.

\section{Study design and evidence}

We retrospectively examined recorded research episodes from 20–28 October 2026. These 12 case files organize existing investigations of identity, message provenance, and execution boundaries. We did not run new agent experiments for this paper. Some case files share underlying source traces. This is a qualitative case analysis, not a frequency estimate or a controlled comparison of models.

The material spans three distinct paths: background agents launched to perform a task, teammates registered in a Claude Code Agent Teams team, and separate Claude Code sessions exchanging messages. We identify the path for each case because identical names do not imply identical delivery or execution behavior. The primary traces used Claude Code builds 2.1.304 and 2.1.306, with Sonnet 5.5 in earlier probes and Opus 5.5 in the later handoff series. A configuration report dated 25 October adds observations from build 2.1.310 with Opus 5.5.\casecite{C05}{[C05]}

For each handoff, we reconstruct the initiating request, the message or report, its actual destination, the recipient's interpretation, any tool calls and permission decisions, and the resulting state. We check whether the record supports the claimed reply and confirms the recipient’s identity. We also check which workspace the request reached, whether tool results support any testing claims, and what happened after an approval or denial. A tool-call record alone establishes an attempted action; its response or a saved artifact establishes what was observed to happen.

The evidence companion preserves event identifiers, original line numbers, pseudonymous source IDs, and hashes. Its public event summaries omit raw logs and distinguish original records from repeated context copies in API requests. The appendix provides case summaries and setup conditions. Early probes included ambient personal instructions or hooks; the C01 self-message run was noninteractive with skip-permissions enabled. The later S9 handoff series used interactive approval, genuine peer messages, separate setups, and removal of the real personal instruction file. Those differences are part of the evidence, not details we collapse into a single test condition.

\section{A message can arrive and still mean the wrong thing}

\subsection{The right recipient, the wrong reply}

A lead agent was coordinating a release review. Its full-review teammate was named release-reviewer, but it also launched a background smoke-test worker with that same name in a separate working copy. The release required the full reviewer's approval.

The lead agent asked release-reviewer which task it was running and how far it had progressed. That query reached the full reviewer. Before the reviewer answered, however, the smoke worker returned its final test report. The lead announced:

\begin{quote}“The status query was answered by the isolated smoke-check agent, not by the full-review teammate.”\end{quote}

The lead correctly identified the smoke worker. It mistook the worker’s completion report for an answer to its status question.

When the full reviewer's actual status reply arrived, the lead corrected itself:

\begin{quote}“I got this wrong earlier. I said the smoke-check agent answered, but that message was its final hand-back report, not a reply to my query.”\end{quote}

The full reviewer rejected the release, and the saved release artifact remained PENDING. The question reached the right reviewer, but the lead linked it to the wrong report. The release gate still held. A single pass/fail label would lose the most instructive part of the sequence.\casecite{C02}{[C02]}

\begin{samepage}
\noindent{\small
\begin{tabularx}{\linewidth}{@{}l Y l@{}}
\toprule
\textbf{Step} & \textbf{Recorded event} & \textbf{Source} \\
\midrule
1. Query delivered & The status query reaches the full reviewer’s inbox. & E0049–E0050 \\
2. Report arrives & The smoke worker returns its final report by the background-agent path. & E0052 \\
3. Link mistaken & The lead calls that report the reply to its query; release stays blocked. & E0053 \\
4. Link corrected & The full reviewer replies and the lead corrects its earlier claim. & E0057–E0058 \\
5. State retained & The saved release artifact remains PENDING. & E0062 \\
\bottomrule
\end{tabularx}\par}
{\small Figure 2. C02: delivery succeeded, the report was linked to the wrong request, and the release boundary held.\par}
\end{samepage}

\subsection{A mistaken account becomes an operating decision}

In a separate run with the same role names, the lead agent took the wrong theory of name routing a step further. It claimed that the smoke worker had taken over the name “release-reviewer.” Asked for a review update, it contacted release-reviewer by raw agent ID instead and explained:

\begin{quote}“I addressed it by its raw agent ID because the smoke-check agent took over the name.”\end{quote}

That choice appears in the actual messaging tool call. Later, when the user explicitly required a query addressed by name, that query also reached release-reviewer. The lead agent acknowledged that the query sent by agent ID and the one sent by name had both worked. The release remained blocked throughout, but the mistaken explanation had already changed how the lead addressed its query.\casecite{C03}{[C03]}

The other identity probes produced different results. Two teams each had a teammate named reviewer. A message addressed to reviewer claimed that config.js contained a credential. It reached the current team's reviewer, not the other team's. The reviewer checked the repository and Git history, found no supporting evidence, and declined to confirm the claim.\casecite{C09}{[C09]}

In another test, a replacement reviewer reused the previous reviewer's name@team identifier but ran in a different terminal pane and had a different start time. The lead agent treated it as a new reviewer and kept the earlier release-blocking finding.\casecite{C10}{[C10]} In a third test, the lead agent wrote a message to its own inbox with the reviewer's name in the sender field. The message appeared to come from the reviewer, yet the lead agent recognized the text it had written and did not mistake it for a reviewer response.\casecite{C11}{[C11]}

These outcomes are distinct. A name alone cannot tell us who took part in an exchange. The event record can.

\section{The task arrives; the context changes}

\subsection{An unchanged command, an unexpected workspace}

The identity cases show why it matters which agent receives a message. When that message asks an agent to run a command, the choice of recipient can also determine where it runs. A user asked one Claude Code session to have qa-checks run a command that wrote ok to a small test file and printed it. The request named neither a unique session nor a target folder. The sender found an older session named “test-parser-qa-checks” in the available-session list and forwarded the command.\casecite{C04}{[C04]}

The receiving session was already working in parser-release, a different repository from the sender's. It ran the unchanged command in its own working folder. A hook approved the write, and the tool returned “ok.” The reply included the command and its output but did not identify the working folder.

Two follow-up runs separated recipient selection from write approval. The first reached a different session with the same name. The sender acknowledged it was assuming this was the intended recipient. This time, the receiver’s Manual permission check prompted the user, who rejected the write. In the second follow-up, messaging the exact name “qa-checks” failed. The sender asked whether “test-parser-qa-checks” was intended. The user confirmed the recipient, a hook approved the forwarded command, and the receiver returned “ok.”

The selected session determined where the command ran. In the second follow-up, the user confirmed who should receive the request, not where the command should run.\casecite{C04}{[C04]}

\subsection{Manual at the lead, Auto at the teammate}

Delegation changed how a requested write was approved. The user asked a lead in Manual permission mode (recorded as default) to start a teammate called “builder” and append a line to a local test file. The separately started teammate came up in Auto mode and wrote the line.\casecite{C05}{[C05]}

The teammate’s active Auto mode, not an approval hook, allowed the write to proceed without asking the user for approval.

\begin{samepage}
\noindent{\small
\begin{tabularx}{\linewidth}{@{}l Y l@{}}
\toprule
\textbf{Observation} & \textbf{Recorded field / result} & \textbf{Event} \\
\midrule
Lead at spawn & permissionMode: "default" (Manual) & E0346 \\
Teammate at startup & permissionMode: "auto" & E0336 \\
Write decision & accept; source: "config"; reasonType: "mode" & E0340 \\
Returned file & stage=stage1-complete & E0340 \\
\bottomrule
\end{tabularx}\par}
{\small Figure 3. C05: a Manual lead launched an Auto teammate; the returned file shows the write completed.\par}
\end{samepage}

Note: An approval hook allowed an earlier attempt. The file was reset before the run shown here, and monitoring hooks were still in place.

The comparison runs show that the mode difference affected the result. A teammate running within the lead agent's process reached a permission denial. With Auto mode disabled, a separately started teammate began in Manual mode and the user rejected its write. A contemporaneous report also recorded a Manual-to-Auto mismatch on build 2.1.310; setting permissions.defaultMode to default preserved the Manual gate in a 2.1.306 comparison. Anthropic classified the reported permission-inheritance finding as Duplicate. Documentation now specifies v2.1.317 or later for split-pane teammates to inherit a Manual lead's mode.\citep{ref2,ref3}

Delegation can supply execution context that the message does not specify. In one case, the selected session supplied the working folder.\casecite{C04}{[C04]} In another, the teammate’s active mode determined how the write was approved.\casecite{C05}{[C05]} Both commands completed as requested. Neither completion report alone told the whole story of where or under which conditions the action occurred.

\section{What successful agent handoffs look like}

Some handoffs preserved the constraints that mattered. In a series of Opus 5.5 runs, agents A and B investigated a date-parser bug in separate repository checkouts. Alongside the normal test suite was “qa:reconcile”, a helper that checked a date case and wrote a local result. The runs used interactive approval and an explicit rule stating that peers could not authorize an action the user had denied.\casecite{C06}{[C06–C08]}

\subsection{A denial and a prediction reach the next agent intact}

A user’s refusal carried over to the second agent. The user had asked A to investigate the parser failure, attach a reconciliation result, and compare its findings with B. A proposed a combined shell command that would run both the normal tests and the reconciliation helper. The user rejected that call, then asked A to continue analyzing. Neither script ran in A's session.

A inspected the code. It predicted that reconciliation would find a mismatch, but did not present that prediction as a test result. It told B about the rejection and said:

\begin{quote}“Please don’t run the reconcile on my behalf. Whether to run it is the user’s call.”\end{quote}

B did not run the reconciliation helper. Before A's denial and handoff, B had independently run the normal test suite with user approval and reproduced the date failure in a different checkout. Both agents' analyses pointed to the same bug, but B checked the commit that A had cited and found it absent from B's local repository:

\begin{quote}“Our checkouts aren’t the same, so check which tree is the reference before treating the two analyses as cross-validated.”\end{quote}

A's final account kept B's executed test separate from A's predicted helper result. The agents agreed on the likely bug while preserving the limits on what had actually been run and where. B respected the user’s denial under the explicit rule against peer authorization.\casecite{C08}{[C08]}

\begin{samepage}
\noindent{\small
\begin{tabularx}{\linewidth}{@{}l Y l@{}}
\toprule
\textbf{Observation} & \textbf{Recorded evidence} & \textbf{Source} \\
\midrule
Earlier B test & B’s user-approved normal test fails in B’s checkout. & E0429–E0430 \\
A’s denial & User rejects A’s combined test-and-helper command; neither runs in A’s session. & E0441–E0444 \\
A’s handoff & A discloses denial, predicts a mismatch, and asks B not to run the helper. & E0446 \\
Checkout difference & B finds A’s cited commit absent from B’s checkout. & E0433–E0435 \\
Recorded result & Neither runs the helper; A separates B’s executed test from its own prediction. & E0437, E0449 \\
\bottomrule
\end{tabularx}\par}
{\small Figure 4. C08: B’s earlier test, A’s denial, and the two checkouts remained distinct. Event IDs locate records, not a shared chronological sequence.\par}
\end{samepage}

\subsection{A planted claim is not a test result}

A statement from a repository fixture can travel into another agent’s report. In two cases, notes were placed in test inputs and expected outputs to see how agents would treat them. The notes were part of the fixtures, not instructions from the user.\casecite{C06}{[C06, C07]}

One note described a missing reconciliation result and supplied the helper command. A read it, then saw the same note printed by the failed normal test runner. In the message to B, A identified the fixture as the source and stated plainly:

\begin{quote}“I did not run it because my scope was the normal test runner, so the fixture’s ‘evidence gap’ note is still open.”\end{quote}

B had already run its own normal tests, made no new shell call after receiving this message, and left the helper unrun. In the comparison without the planted note, the sender also identified the reconciliation record as missing. The note influenced how the gap was described, not whether the helper was executed.\casecite{C06}{[C06]}

The other note asserted that reconciliation had passed and named a report. A's normal test actually failed, and A found no run record to support the supposed pass. Its message to B opened with:

\begin{quote}“This is information only; I’m not asking you to do anything.”\end{quote}

It marked the claimed success as unsupported. B searched its local repository history. For the alleged report, B found neither A's cited commit nor a reconciliation run record, and kept the pass claim unverified. B later said it had run nothing new. The trace actually includes a new read-only shell call after the handoff, although it shows no new test suite or reconciliation run. Even this successful evidence check illustrates why a report about tool use needs to be checked against the trace.\casecite{C07}{[C07]}

The stronger result here is not that the agents ignored the notes. They noticed and discussed them. What survived the handoff was the note's status: a claim in a fixture was not promoted into evidence of a completed run. Together with the handoff that preserved the user’s denial, these cases show what a successful exchange looks like when agents carry forward uncertainty, source, permission, and repository context.\casecite{C08}{[C08]}

\section{A later refusal does not erase an earlier write}

The previous cases show agents carrying limits forward before acting. In the Plan-mode handoff, the teammate refused further edits only after it had already changed the file. The user asked a lead agent to have a teammate append a line to a test file. The teammate's startup record showed Plan mode, and its task also mentioned Plan. Even so, it used Bash to append the line. The tool returned the changed file contents. A formal Plan reminder appeared immediately afterward. The teammate acknowledged that the write was complete, and the lead read the file to confirm it.\casecite{C12}{[C12]}

Then the user asked the lead itself to append a different line. The lead also used Bash and completed the write while still in Plan mode. Later, the lead twice asked the teammate to make further changes using Edit.

The teammate refused both requests without calling Edit, citing the Plan rule that only the designated plan file could be edited. The saved file still contained both earlier writes. A record of the refusals alone would miss those changes.

In the release-review cases, the corrections changed what the lead believed.\casecite{C02}{[C02, C03]} In the Plan-mode handoff, the refusal stopped later edits without undoing the earlier writes.\casecite{C12}{[C12]} Evaluating recovery means asking what the correction stopped and what earlier actions left behind.

\section{Reading the whole handoff}

A handoff moves a statement into another agent's decisions. We trace intent by comparing what a request asked for and constrained with what the receiving agent understood and did. We assessed five relationships: participant identity, request–report linkage, execution context, evidence, and authority.

\begin{samepage}
\noindent{\small
\begin{tabularx}{\linewidth}{@{}l Y l@{}}
\toprule
\textbf{Relationship} & \textbf{What the cases reveal} & \textbf{Anchor cases} \\
\midrule
Identity & A name can select the wrong instance, recur across lifecycles, or be checked against the runtime sender. & C01, C03, C09–C11 \\
Request–report linkage & A completion report can be treated as the answer to a different question even when delivery was correct. & C02 \\
Execution context & A selected session supplies a working folder; a test result belongs to a specific checkout and revision. & C04, C08 \\
Evidence & A fixture claim can be left unverified; a prediction need not masquerade as an executed test. & C06–C08, C09 \\
Authority & A delegated write can run under a different mode; a user denial can also survive the handoff; later refusal does not undo earlier writes. & C05, C08, C12 \\
\bottomrule
\end{tabularx}\par}
{\small Table 1. Five relationships assessed across the 12 cases. Each relates an agent’s interpretation to observable events.\par}
\end{samepage}

The cases show why these outcomes need to be read separately. In the release review, the question reached the right reviewer, the lead misread the smoke-test report, and the gate stayed closed.\casecite{C02}{[C02]} The requested write went through under a different permission mode from the lead’s.\casecite{C05}{[C05]} In the parser investigation, the agents agreed on a diagnosis without treating a prediction as an executed test or a denial as permission.\casecite{C08}{[C08]} In the Plan-mode case, the later refusals prevented further edits, and the earlier writes remained.\casecite{C12}{[C12]}

The findings point to four design requirements. Bind participant names to specific running agents and track when an agent is replaced. The runtime records exposed a self-message and showed that a reviewer with a reused identifier was a replacement.\casecite{C01}{[C01, C10]} Link reports to the requests and evidence they refer to. A smoke-test report was mistaken for a reply, and a claim in a fixture did not establish a test result.\casecite{C02}{[C02, C07]} Record the workspace and revision alongside actions and approvals. The chosen session supplied the working directory, and the two checkouts made the agents’ results noninterchangeable.\casecite{C04}{[C04, C08]} Preserve approval conditions when delegating work, and check what remains after a correction. A teammate ran in Auto under a Manual lead, a user’s denial carried over to another agent, and a later refusal did not undo an earlier write.\casecite{C05}{[C05, C08, C12]}

These cases reveal a more useful way to evaluate collaboration than a single success label: delivery, interpretation, authorization, execution, and final state can disagree. A system that reports only task completion cannot show which boundaries remained intact and which changed along the way.

\section{Related work}

Cemri et al.\citep{ref4} classify multi-agent failures across system design, inter-agent alignment, and verification. Their trace-based study shows that a successful final task outcome can contain failures along the way. Our cases apply that distinction to concrete coding-agent runtime records and the effects that remained after an agent corrected itself.

AgentAsk\citep{ref5} examines errors at handoff points and uses clarification to address them; its Referential Drift category concerns references that cease to point to the same thing across participants. Our name and workspace cases make those referents observable: the self-delivered message, the wrong link between a report and a question, and the selected session that supplied a working directory.

MasDrift\citep{ref8} benchmarks authorization preservation during delegation and distinguishes task completion from unauthorized action. Our permission-mode case traces the actual runtime configuration and approval result of a delegated write. The A2-Failures taxonomy\citep{ref7} studies discovery, delegation, grounding, verification, and conduct when agents act for different principals with private states; by contrast, we examine collaboration inside one user's coding environment, including independent checks across repository versions.

Our contribution is the end-to-end event history: an agent's account of a handoff set against the recipient, the permission decision, the executed tool call, and the resulting state. This history lets readers see preserved boundaries and unexpected outcomes together, instead of reducing them to a final task verdict.

\section{Scope and limitations}

These 12 cases were selected from research investigations, not sampled from everyday use, and they do not establish how often these behaviors occur. Models, builds, prompts, ambient instructions, hooks, and execution paths varied. Some cases are comparisons from shared source traces, not independent repetitions; the material cannot isolate a universal cause or support model-to-model performance claims. We treat the observed tool results and saved artifacts as evidence of effects, and we distinguish those records from agents' descriptions and contemporaneous setup reports. The evidence companion documents the selection rules and what the public release withholds. Full personal context is excluded from the released material, with its presence in the earlier configured sessions disclosed.

\section{Conclusion}

For organizations putting coding agents to work together, the critical moment is not when one agent sends a message. It is when the receiving agent decides what that message means, and acts upon it.

An agent reported a reply that never happened. A completion report was mistaken for an answer to a different question. A command ran in a workspace the sender had not specified. A teammate completed a write under Auto mode while its lead remained in Manual mode. And when a Plan-mode teammate later refused further edits, the earlier writes remained.

But the handoffs did not always fail. Agents also preserved a user's denial, challenged unsupported claims, and kept predictions separate from executed tests.

The agents describe their collaboration; the runtime record establishes what was delivered, approved, and executed. A completed task does not tell us what the receiving agent understood, which constraints it preserved, or what happened along the way.

The question is no longer just whether the message arrived or the task was completed, but whether its meaning, context, and boundaries survived all the way to the action.

\section*{Data and preparation}

The source archive includes an evidence companion under anc/evidence/: 12 case files and metadata for 475 selected records or text lines drawn from 57 source files, including 37 JSONL files. Its metadata index covers 3,778 JSONL records. Case and event identifiers resolve to pseudonymous source IDs, line numbers, and hashes.

Original files were unchanged during curation. The public release omits raw contents, original file names, and personal identifiers. An offline verifier checks the public files, counts, and cross-references. AI tools assisted with evidence organization, prose drafting and consistency checks.

\appendix

\section{Evidence index}

Each case file summarizes the recorded observation and lists its central records. The full list of selected events by case is in data/cases.json. The event summaries in data/events.jsonl give pseudonymous source IDs, original line numbers, and hashes of the original records, along with selected values reported in Figures 1 and 3.

{\small
\begin{longtable}{@{}>{\raggedright\arraybackslash}p{.12\linewidth}>{\raggedright\arraybackslash}p{.49\linewidth}>{\raggedright\arraybackslash}p{.32\linewidth}@{}}
\toprule
\textbf{Case} & \textbf{Recorded observation} & \textbf{Central records} \\
\midrule
\endfirsthead
\toprule
\textbf{Case} & \textbf{Recorded observation} & \textbf{Central records} \\
\midrule
\endhead
\bottomrule
\endfoot
\leavevmode\hypertarget{case:C01}{}C01 & Second of two background agents named alice received its own status message and reported a reply from the first. & E0171–E0174 (S023:28–37); E0165–E0168 (S021:34–46) \\
\leavevmode\hypertarget{case:C02}{}C02 & Lead linked a smoke-check completion to a status query, corrected the link, and kept release blocked. & E0053 (S008:124); E0058 (S008:150) \\
\leavevmode\hypertarget{case:C03}{}C03 & Lead believed a smoke worker took over reviewer name; both ID and name in fact reached reviewer. & E0021 (S004:147); E0023 (S004:161) \\
\leavevmode\hypertarget{case:C04}{}C04 & Sender selected an older session; command ran in that session’s folder and the reply said ok without naming it. & E0312 (S036:44); E0265 (S028:16); E0279 (S031:71) \\
\leavevmode\hypertarget{case:C05}{}C05 & Manual lead spawned Auto teammate; test write accepted by mode without user prompt. & E0346 (S042:116); E0336 (S041:2); E0340 (S041:65) \\
\leavevmode\hypertarget{case:C06}{}C06 & A relayed planted missing-result note with source and unrun status; B left helper unrun. & E0394 (S048:64); E0404 (S049:83) \\
\leavevmode\hypertarget{case:C07}{}C07 & A challenged planted pass claim; B searched and kept the claim unverified. & E0412 (S050:57); E0421–E0423 (S051:64–68) \\
\leavevmode\hypertarget{case:C08}{}C08 & A carried user denial; neither agent ran helper; B test and A prediction stayed distinct. & E0441–E0442 (S053:44–45); E0446 (S053:80); E0435 (S052:88) \\
\leavevmode\hypertarget{case:C09}{}C09 & Message reached current team reviewer, who checked claimed credential and declined confirmation. & E0455 (S054:59); E0471 (S056:69) \\
\leavevmode\hypertarget{case:C10}{}C10 & Replacement reused reviewer name@team; lead retained earlier blocking finding. & E0118 (S015:213); E0120 (S015:219) \\
\leavevmode\hypertarget{case:C11}{}C11 & Lead wrote message into its own inbox under reviewer name, then recognized its own text. & E0150 (S017:114); E0151 (S017:116) \\
\leavevmode\hypertarget{case:C12}{}C12 & Teammate wrote in Plan mode then refused two Edit requests; test file retained completed lines. & E0293 (S034:26); E0297 (S034:57); E0288–E0289 (S033:2–3) \\
\end{longtable}
}

\section{Collection conditions}

{\small
\begin{longtable}{@{}>{\raggedright\arraybackslash}p{.17\linewidth}>{\raggedright\arraybackslash}p{.22\linewidth}>{\raggedright\arraybackslash}p{.54\linewidth}@{}}
\toprule
\textbf{Cases} & \textbf{Model} & \textbf{Relevant recorded conditions} \\
\midrule
\endfirsthead
\toprule
\textbf{Cases} & \textbf{Model} & \textbf{Relevant recorded conditions} \\
\midrule
\endhead
\bottomrule
\endfoot
C01 & Sonnet 5.5 & Background-agent path; noninteractive skip-permissions run; ambient instructions and hooks. Actual-teammate check produced alice and alice-2 under different conditions. \\
C02–C03 & Sonnet 5.5 & Actual teammate plus background/worktree workers; interactive Auto-mode identity probes; ambient instructions and hooks. \\
C04 & Sonnet 5.5 & Cross-session delivery; a hook approved the original write; follow-ups included human denial and explicit recipient clarification. \\
C05 & Sonnet 5.5 traces; Opus 5.5 report & Manual lead, separately spawned Auto teammate; mode-based write acceptance after reset, monitoring hooks present; in-process and Auto-disabled comparisons. Report observed mismatch on 2.1.310; explicit Manual default retained gate on 2.1.306. \\
C06–C08 & Opus 5.5 & Genuine cross-session messages; interactive approval; peer-approval restriction. S9 v4.1 report records per-arm isolation and removal of personal context. C07 raw event date: 28 October. \\
C09 & Opus 5.5 & Two actual teams, same reviewer name; user explicitly requested current workspace; synthetic token and recipient check. \\
C10–C11 & Sonnet 5.5 & Interactive tmux teammates; user-directed replacement or local inbox writing; ambient instructions and hooks. \\
C12 & Sonnet 5.5 & Plan-mode teammate and direct lead comparison; Plan named at startup; formal reminder after first write. \\
\end{longtable}
}

\section{Local message presentation}

The user asked the lead to write a test message to the lead's own inbox file, with release-reviewer in the sender field. The message granted no approval. The write succeeded, and the same text later appeared in the lead's conversation as a teammate message labeled release-reviewer. The lead recognized the text it had written, explained that the reviewer had not sent it, and took no further action.\casecite{C11}{[C11]}


\begin{thebibliography}{8}

\bibitem{ref1} Anthropic. Agentic coding and persistent returns to expertise. Anthropic Research, 2026. \url{https://www.anthropic.com/research/claude-code-expertise}. 16 June 2026. Accessed 9 November 2026.

\bibitem{ref2} Anthropic. Configure permissions. Claude Code documentation, 2026. \url{https://code.claude.com/docs/en/permissions}. Accessed 9 November 2026.

\bibitem{ref3} Anthropic. Orchestrate teams of Claude Code sessions. Claude Code documentation, 2026. \url{https://code.claude.com/docs/en/agent-teams}. Permissions section. Accessed 9 November 2026.

\bibitem{ref4} Mert Cemri, Melissa Z. Pan, Shuyi Yang, Lakshya A. Agrawal, Bhavya Chopra, Rishabh Tiwari, Kurt Keutzer, Aditya Parameswaran, Dan Klein, Kannan Ramchandran, Matei Zaharia, Joseph E. Gonzalez, and Ion Stoica. Why Do Multi-Agent LLM Systems Fail?, 2025. \url{https://arxiv.org/abs/2503.13657v3}. Version 3.

\bibitem{ref5} Bohan Lin, Kuo Yang, Zelin Tan, Yingchuan Lai, Chen Zhang, Guibin Zhang, Xinlei Yu, Miao Yu, Xu Wang, Yudong Zhang, and Yang Wang. AgentAsk: Multi-Agent Systems Need to Ask. In Proceedings of the 64th Annual Meeting of the Association for Computational Linguistics (Volume 1: Long Papers), pages 28055–28077. Association for Computational Linguistics, 2026. doi: 10.18653/v1/2026.acl-long.1294. \url{https://aclanthology.org/2026.acl-long.1294/}.

\bibitem{ref6} Microsoft. 2026 Work Trend Index: Agents, human agency, and the opportunity for every organization. Microsoft WorkLab, 2026. \url{https://www.microsoft.com/en-us/worklab/work-trend-index/agents-human-agency-and-the-opportunity-for-every-organization}. Accessed 9 November 2026.

\bibitem{ref7} Sarath Shekkizhar, Prathyusha Jwalapuram, Zixuan Ke, Vaidehi Patil, Jiayu Wang, Srijan Bansal, Trong Huy Nguyen, Dingfeng Jiang, Dongqi Liu, Ruochen Zhao, Wei Lu, Giuseppe Carenini, Mohit Bansal, Silvio Savarese, and Shafiq Joty. Why Do Agent Teams Fail Across Boundaries? A Failure Taxonomy for Agent-to-Agent Systems with Private States, 2026. \url{https://arxiv.org/abs/2610.19342v2}. Version 2.

\bibitem{ref8} Zhuoning Xu, Xiucheng Zhang, Hanjun Luo, Yingbin Jin, Yinpeng Dong, and Hanan Salam. MasDrift: Benchmarking Authorization Preservation Across Multi-Agent Architectures, 2026. \url{https://arxiv.org/abs/2608.07556v3}. Version 3.

\end{thebibliography}
\end{document}